%% file: main.tex
\documentclass[10pt,letterpaper,twocolumn]{article}
\ifdefined\pdfminorversion\pdfminorversion=7\fi
\usepackage[T1]{fontenc}
\usepackage{lmodern}
\usepackage[utf8]{inputenc}
\usepackage[letterpaper,top=0.75in,bottom=0.79in,left=0.73in,right=0.73in]{geometry}
\usepackage{graphicx,booktabs,array,tabularx,amsmath,amssymb}
\usepackage{xcolor}
\usepackage[colorlinks,allcolors=blue!45!black,bookmarksnumbered]{hyperref}
\newcommand{\PaperTitle}{Beyond Joint Angles: Exploring Structured Kinematic Representations for LLM-Based Motion Understanding}
\newcommand{\AuthorCheng}{Xiangxin Cheng}
\newcommand{\AuthorWang}{Yue Wang}
\newcommand{\AuthorZhou}{Hongyu Zhou}
\newcommand{\AuthorZhang}{Guanglei Zhang}
\newcommand{\AuthorLiu}{Tao Liu}
\newcommand{\PaperAuthors}{\AuthorCheng, \AuthorWang, \AuthorZhou, \AuthorZhang, \AuthorLiu}
\hypersetup{pdftitle={\PaperTitle},pdfauthor={\PaperAuthors},
  pdfsubject={Structured kinematic representations for candidate-answer motion question answering}}
\usepackage{microtype}
\title{\bfseries \PaperTitle}
\author{%
  \begin{minipage}{0.96\textwidth}
  \centering
  \normalsize \AuthorCheng\textsuperscript{1}, \AuthorWang\textsuperscript{2},
  \AuthorZhou\textsuperscript{3}, \AuthorZhang\textsuperscript{4},
  \AuthorLiu\textsuperscript{1}\\[0.35em]
  \small
  \textsuperscript{1}Beihang University, Beijing, China\\
  \textsuperscript{2}Department of Neurology, Beijing Tiantan Hospital, Capital Medical University, Beijing, China\\
  \textsuperscript{3}Neurology Centre, Beijing Tiantan Hospital, Beijing, China\\
  \textsuperscript{4}School of Biological Science and Medical Engineering, Beihang University, Beijing 100191, China
  \end{minipage}}
\date{}
\begin{document}
\twocolumn[
\begin{@twocolumnfalse}
\maketitle
\begin{abstract}
\input{sections/abstract}
\end{abstract}
\vspace{1.2em}
\end{@twocolumnfalse}
]
\input{sections/introduction}
\input{sections/related_work}
\input{sections/methods}

\input{sections/experiments}
\input{sections/results}
\input{sections/discussion}
\input{sections/conclusion}
\begingroup
\footnotesize
\raggedright
\interlinepenalty=10000
\bibliographystyle{unsrt}
\bibliography{references}
\endgroup
\clearpage
\onecolumn
\appendix
\input{appendix/implementation}
\input{appendix/details}
\input{appendix/cases}
\clearpage
\input{appendix/chat_example}
\end{document}

%% file: sections/abstract.tex
Effective human motion understanding with large language models (LLMs) requires representations that capture meaningful kinematic information in textual form. Existing Structured Motion Descriptions (SMD) primarily describe individual joint-angle changes and global movement, leaving open how multi-joint relationships and temporal organization contribute to motion understanding. Inspired by biomechanics, we investigate three complementary kinematic representations: inter-joint coordination, shared motion phases with regional activity, and proximal--distal chain relations. Under a common LoRA adaptation protocol using Qwen2.5-7B-Instruct, we evaluate eight representation configurations that vary information content, token budget, and record organization across 926 test questions covering 321 motions from BABEL-QA and HuMMan-QA.

In an exploratory analysis of 230 body-part questions, all seven variants outperform the Compact SMD baseline. Joint Phases achieves the largest improvement, increasing accuracy from 66.09\% to 75.22\% (unadjusted 95\% motion-cluster bootstrap CI for the difference: 4.37--14.09 percentage points), with gains on both datasets. Notably, 16 of the 21 net additional correct answers concern body-part involvement before or after a reference event. Action and direction accuracy show no consistent improvement across representations. These findings highlight the importance of aligning kinematic representation design with the semantic and temporal information requirements of motion understanding tasks.

%% file: sections/introduction.tex
\section{Introduction}
Recent motion--language models learn representations for both motion generation and understanding~\cite{motiongpt2,motiongpt3}. MotionLLM also uses video alongside motion for behavior understanding~\cite{motionllm}. Structured Motion Descriptions (SMD) translate skeletal motion into text that a large language model can read without a learned motion encoder~\cite{smd}. Their records describe changes in joint angles and pelvis trajectories. This approach leaves open which kinematic information the text should present for the question being asked.

Biomechanics offers complementary views of the same movement. Motor abundance allows different patterns of joint motion to achieve similar task outcomes~\cite{latash2012}. Research on post-stroke reaching likewise distinguishes endpoint performance from interjoint coordination~\cite{tomita2017}. Joints can change together, body regions can become active within a shared phase, and a limb endpoint can move through changes in several linked segments. Channel-specific records can localize activity, such as an elbow bending, while recognizing a whole-body action may require relating that activity to a step or a turn. Questions about what happened before or after an event also require locating the reference event.

With a finite token budget, a motion description must allocate space among measurements relevant to different questions. Allocating more space to the original description, adding a different kind of information, and reordering the same records are distinct choices. We examine how these choices change answers to action, body-part, and direction questions.

\begin{figure*}[t]
\centering
\includegraphics[width=\textwidth]{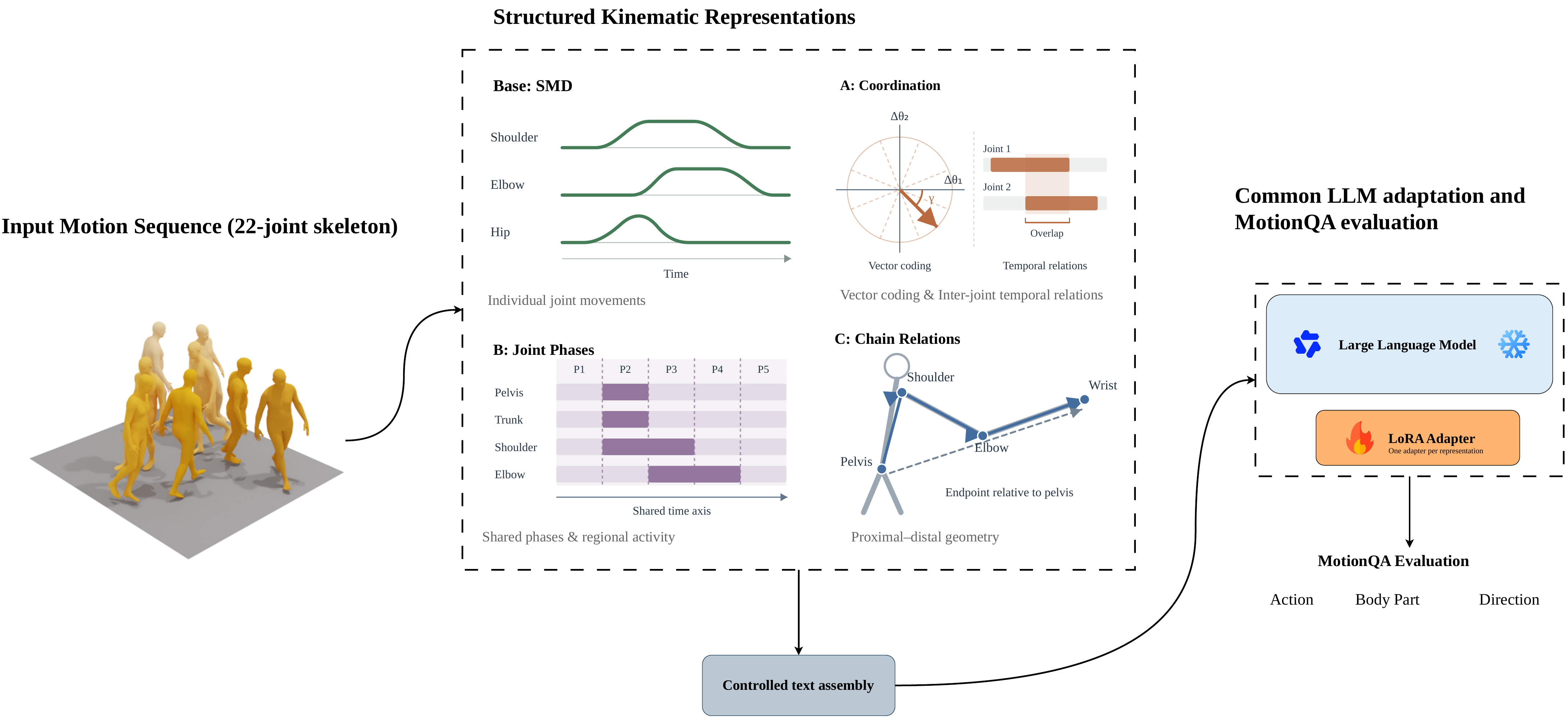}
\caption{\textbf{Overview of the structured kinematic representation framework for LLM-based motion understanding.} Human motion is represented through four complementary descriptions: baseline SMD, inter-joint coordination, shared motion phases and regional activity, and proximal--distal chain relations. The four insets are schematic. These descriptions are assembled into structured text under controlled selection, token budgets, and ordering. Each representation configuration is independently adapted using LoRA on a shared frozen LLM backbone and evaluated on three MotionQA query types: Action, Body Part, and Direction.}
\label{fig:framework}
\end{figure*}

We extend Compact SMD with Coordination, Joint Phases, and Chain Relations (Figure~\ref{fig:framework}). These extensions describe inter-joint coordination, shared motion phases with regional activity, and proximal--distal chain geometry, respectively. We fit separate adapters under a common protocol for Compact SMD, for each extension added alone, and for all three together. Three control comparisons examine the SMD budget, the type of additional information, and the ordering of identical phase records. On the same BABEL-QA and HuMMan-QA questions, Joint Phases yields the largest body-part gain, while action and direction accuracy show no consistent improvement across variants.

%% file: sections/related_work.tex
\section{Related Work}
\label{sec:related}

\paragraph{Motion question answering.}
The same motion can support several questions because an action may overlap another event or occupy only a small part of a recording. BABEL supplies time-aligned action annotations, including overlapping labels~\cite{babel}. Endo et al.\ used these annotations to construct BABEL-QA and introduced NSPose, which learns motion concepts and composes operators to answer questions about specific intervals~\cite{babelqa}. IMoRe uses program functions to guide attention to different levels of a motion transformer. Its authors also constructed a question-answering dataset from HuMMan, a multimodal collection of human movements~\cite{imore,humman}. These tasks distinguish the attribute requested in a question from the event used to locate it. A question about the body part used before a squat, for example, requires an action as a reference and a body part as the answer.

\paragraph{Motion as input to a language model.}
Guo et al.\ learn a latent representation of short motion snippets for text-conditioned generation~\cite{guo2022}. MotionGPT learns a discrete motion vocabulary and models motion tokens alongside text for tasks including motion captioning~\cite{motiongpt}. MotionGPT3 uses continuous motion latents and separate processing streams for motion and text~\cite{motiongpt3}.

\paragraph{Rule-based motion and pose descriptions.}
PoseScript starts from deterministic geometric measurements of 3D keypoints and combines rule-derived pose codes into descriptions of individual poses~\cite{posescript}. PoseFix describes changes between paired poses for editing~\cite{posefix}. SMD converts joint trajectories into text using a deterministic procedure that names angular changes and global movement~\cite{smd}. Its descriptions expose the time interval and channel for each event. We use this temporal interface for dynamic motion QA, varying which kinematic measurements are presented and how records are ordered while keeping the source motion fixed.

\paragraph{Relational motion representations.}
Prior work derived movement primitives from segmented trajectories~\cite{fod2002} and represented inter-part rotations and translations as Lie-group trajectories for action recognition~\cite{vemulapalli2014}. Vector coding characterizes how two kinematic variables change together. Chang et al.\ used the orientation of trajectories in angle--angle space to distinguish coordinated changes from intervals dominated by one segment during walking~\cite{vectorcoding}. We adapt this geometric idea to fixed pairs of skeletal angle channels, retaining signed directions over short windows. The other extensions summarize activity across channels on a shared timeline or track the relative trajectories of endpoints along a limb. Each makes a different aspect of the same recorded motion available for answering a question.

%% file: sections/methods.tex
\section{Structured Kinematic Representations}
\label{sec:methods}

\paragraph{A common geometric input.}
Each clip supplies 22 joint positions in meters at the 20\,Hz rate used by the SMD release~\cite{smd}. The world axes point right, forward and up. Frame $i$ occurs at $i/20$ seconds. In a half-open interval $[a,b)$, net change uses samples $a$ and $b-1$. The released Top-3 description includes pelvis translation and records for the three angle channels with the largest raw ranges over that clip. Multiple channels can belong to the same joint.

Our extensions derive 26 geometric angle proxies from the same positions, using SMD's sign conventions and segment or local-frame geometry. For example, knee flexion is the angle between the directed thigh and shank vectors, whereas the shoulder axial-rotation proxy also uses forearm direction. Short segments, degenerate projections and poorly conditioned rotation estimates carry explicit validity masks. We unwrap periodic angles over valid runs, smooth positions and angles, then classify angular and pelvis-axis velocities by sign with separate entry and exit thresholds. This yields increasing, decreasing, stable and unavailable samples. We use these observations in three ways.

\paragraph{Coordination.}
For each of 16 fixed channel pairs $(i,j)$, a centered 0.15\,s window gives changes $(\Delta\theta_i,\Delta\theta_j)$. Following vector coding~\cite{vectorcoding}, we compute the orientation in the angle--angle plane,
\begin{equation}
 \gamma=\operatorname{atan2}(\Delta\theta_j,\Delta\theta_i)\bmod 2\pi .
\end{equation}
Following distinctions in modified vector coding~\cite{vectorcoding,needham2015}, our eight signed sectors distinguish co-directional or opposing changes and changes dominated by one channel. Stable, unresolved and unavailable windows retain separate codes. A second record describes when both channels are active. With activity supports $I_i,I_j$, relative overlap is $|I_i\cap I_j|/|I_i\cup I_j|$ on jointly observable time. Local records include observable onset and offset lags, and neighboring activities within 0.40\,s when neither event has an overlapping counterpart.

\paragraph{Joint Phases.}
We characterize whole-body movement using a single temporal partition shared by 26 angular channels and three pelvis translation channels.

\emph{Shared phase segmentation (B1).}
We detect onsets, offsets, and directional reversals from per-channel activity states and screen them by excursion. We cluster events from distinct channels over a span of at most 0.15\,s. A candidate boundary requires a strong excursion on one channel or a change in the prevailing activity states of at least two channels across the adjacent time windows. Duration and boundary-support checks limit fragmentation. The resulting variable-length phases are defined by kinematics alone.

\emph{Phase-level representation (B2).}
Within each phase, we summarize activity in the pelvis, trunk, head/neck, and four limbs. A region is active if any of its constituent channels is active at any frame. Stability requires all constituent channels to be fully observed and inactive throughout the phase. We flag incomplete coverage separately. Channel-level descriptors include directional frame counts, observed ranges, and net changes between phase endpoints when both are observable. Different regions can be active at different frames within the same phase. Appendix~\ref{app:implementation} details the thresholds and boundary-selection rules.

\paragraph{Chain Relations.}
For each arm or leg, we describe endpoint trajectories in world and moving pelvis coordinates, along with distances to reference points on the chain. For the displacement decomposition, we express \emph{all} positions and segment vectors in the same fixed world coordinate system. For a wrist or foot $e$, let $\mathbf{s}_k$ be the successive directed vectors from the pelvis $P$ to $e$. Taking the change between the endpoints of an observable interval gives
\begin{equation}
 \Delta\mathbf{p}_e=\Delta\mathbf{p}_P+\sum_k\Delta\mathbf{s}_k .
\end{equation}
Projections show when segment-vector changes reinforce or cancel one another. A forearm term measures the change in the elbow-to-wrist vector, which depends on both proximal motion and local articulation.

\paragraph{Text assembly.}
Fixed templates select fields from each eligible kinematic record and format them as a text line. A Joint Phases state line lists active regions, flags coverage gaps, and can include one representative angle and one pelvis axis. It rounds angular change to tenths of a degree and displacement to thousandths of a meter. Compact SMD retains the released text at its original precision. We tokenize the lines and admit whole lines within fixed slots. The 8,192-token motion budget reserves 64 tokens for assembly, 2,032 for Compact SMD, and 1,016 for each of six extension slots. Selection uses motion records alone and spreads them over time, cycling through types and entities for the extensions. We arrange the selected lines chronologically within each slot and join the enabled slots. Appendix~\ref{app:implementation} gives the thresholds and channel lists.

\input{sections/representation_example}

%% file: sections/representation_example.tex
\par\smallskip
\noindent\begin{minipage}{\columnwidth}
\hrule\smallskip
\small
\textbf{One motion, two descriptions.} Each excerpt shows one input row for the same HuMMan-QA motion.

\smallskip\noindent\emph{Compact SMD row, present in both inputs}\\
{\sffamily Joint Angles / Left Knee / Left Knee Angle (bending): increases:
3\textdegree{} \(\rightarrow\) 124\textdegree{} [0.9s--2.9s]}

\smallskip\noindent\emph{Additional Joint Phases row, one shared frame interval}\\
{\sffamily [40,45) Adaptive phase 4 \textbar{} active pelvis/\allowbreak trunk/\allowbreak both
arms/\allowbreak both legs \textbar{} left knee flexion 5 increasing frames, net
+18.9\textdegree{} \textbar{} pelvis world up 5 downward frames, net -0.106m}

\smallskip\noindent\emph{Question.} What body part does the person use before they use their Legs?

\noindent\emph{Evaluation.} Compact SMD answered \emph{Hips} and Joint Phases
answered \emph{Full Body}, the reference label.
\smallskip\hrule
\end{minipage}
\par\smallskip

%% file: sections/experiments.tex
\section{Experimental Setup}
\label{sec:setup}

\paragraph{Data and tasks.}
We use BABEL-QA and HuMMan-QA from the SMD release~\cite{smd}. BABEL-QA builds on BABEL annotations of AMASS motions~\cite{babel,babelqa,amass}. HuMMan-QA uses the HuMMan collection~\cite{imore,humman}. Within each dataset, we remove clips with cross-split membership from training and validation, retaining all published test questions. This gives disjoint splits by motion ID (Table~\ref{tab:setup}). Subject-level overlap was not assessed. Action, Body Part and Direction are distinct query targets. Before, After, In-between and While specify an event relation across these targets. We evaluate on four to ten released choices per question in their original order.

\input{tables/setup}

\paragraph{Representation conditions.}
Compact SMD provides the training-matched baseline. Three conditions add Coordination, Joint Phases or Chain Relations separately, and SMD + All Extensions combines them. The base block and the other enabled blocks stay fixed when a module is removed. Expanded-budget SMD gives the Top-3 selector the full motion budget. SMD + Additional Angles uses the same base and adds individual-angle records from the released All-26 description, targeting the prompt length of SMD + Joint Phases. Part-ordered Joint Phases groups the phase-state lines by body region while keeping the same records, values, intervals and token count as SMD + Joint Phases. Appendix~\ref{app:breakdowns} reports these conditions alongside the result for the published SMD adapter.

\input{tables/test_main}

\begin{figure*}[t]
\centering
\includegraphics[width=.86\textwidth]{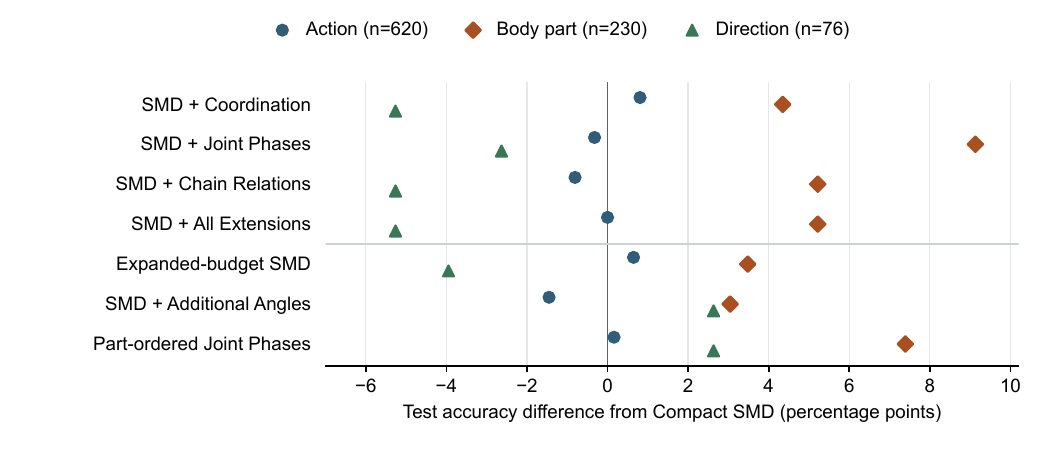}
\caption{Test accuracy difference from Compact SMD on the same 620 Action, 230 Body Part, and 76 Direction questions. Points show the selected adapters. Only Joint Phases gains more than nine percentage points on Body Part, while its Action and Direction differences are negative.}
\label{fig:query}
\end{figure*}

\paragraph{Independent adaptation.}
For each condition we train a separate rank-16 LoRA adapter~\cite{lora} on the same frozen Qwen2.5-7B-Instruct base~\cite{qwen} with double-quantized 4-bit NF4 weights~\cite{qlora}. Training uses five epochs and a single shared random seed. Each question contributes its mean loss over the answer and end-of-message tokens. We select the earliest epoch with the highest pooled validation accuracy. Appendix~\ref{app:implementation} gives the training settings.

\paragraph{Inference and scoring.}
We decode greedily with up to 32 new tokens and use the released answer parser to map generated text or a letter to a choice. Accuracy uses all questions as the denominator, with failed answers scored as incorrect. Appendix~\ref{app:chat-example} gives the supervision format and an inference prompt.

\paragraph{Paired comparisons.}
We pair predictions by dataset, motion ID and question ID and report question-weighted differences in accuracy. Unadjusted 95\% percentile intervals use 5,000 bootstrap draws of motion clusters stratified by dataset. The pooled Body Part analysis is post hoc. Its focus and contrast family were chosen after inspecting the initial benchmark results. We use two-sided sign-permutation tests on the net change in correct answers per motion and apply Holm correction across the nine pooled Body Part contrasts within each split~\cite{holm}.

%% file: tables/setup.tex
\begin{table}[tb]
\centering
\small
\caption{Motion-disjoint splits. Each cell gives clips / questions.}
\label{tab:setup}
\setlength{\tabcolsep}{3pt}
\begin{tabular}{@{}lrrr@{}}
\toprule
Split & BABEL-QA & HuMMan-QA & Pooled \\
\midrule
Train & 771 / 1,800 & 631 / 2,053 & 1,402 / 3,853 \\
Validation & 167 / 384 & 143 / 522 & 310 / 906 \\
Test & 171 / 393 & 150 / 533 & 321 / 926 \\
\bottomrule
\end{tabular}
\end{table}

%% file: tables/test_main.tex
\begin{table*}[tbp]
\centering
\small
\caption{Test results, shown as correct answers (accuracy in \%). Dataset columns pool all query types. Query columns pool both datasets. The last three rows report the representation controls.}\label{tab:test-main}
\setlength{\tabcolsep}{3.4pt}
\begin{tabular}{@{}lrrrrrr@{}}
\toprule
Representation & BABEL & HuMMan & Action & Body part & Direction & Overall \\
Questions & 393 & 533 & 620 & 230 & 76 & 926 \\
\midrule
Compact SMD & 269 (68.45) & 472 (88.56) & 535 (86.29) & 152 (66.09) & 54 (71.05) & 741 (80.02) \\
SMD + Coordination & 268 (68.19) & 484 (90.81) & 540 (87.10) & 162 (70.43) & 50 (65.79) & 752 (81.21) \\
SMD + Joint Phases & 271 (68.96) & 487 (91.37) & 533 (85.97) & 173 (75.22) & 52 (68.42) & 758 (81.86) \\
SMD + Chain Relations & 264 (67.18) & 480 (90.06) & 530 (85.48) & 164 (71.30) & 50 (65.79) & 744 (80.35) \\
SMD + All Extensions & 263 (66.92) & 486 (91.18) & 535 (86.29) & 164 (71.30) & 50 (65.79) & 749 (80.89) \\
\midrule
Expanded-budget SMD & 275 (69.97) & 475 (89.12) & 539 (86.94) & 160 (69.57) & 51 (67.11) & 750 (80.99) \\
SMD + Additional Angles & 269 (68.45) & 472 (88.56) & 526 (84.84) & 159 (69.13) & 56 (73.68) & 741 (80.02) \\
Part-ordered Joint Phases & 270 (68.70) & 491 (92.12) & 536 (86.45) & 169 (73.48) & 56 (73.68) & 761 (82.18) \\
\bottomrule
\end{tabular}
\end{table*}

%% file: sections/results.tex
\section{Results}
\label{sec:results}
\subsection{Body-part gains with Joint Phases on both datasets}
Adding Joint Phases to Compact SMD raised test accuracy on body-part questions from 152/230 (66.09\%) to 173/230 (75.22\%). Of the paired answers, 27 changed from incorrect to correct and six changed from correct to incorrect. The gain of 9.13 percentage points (pp) had a nominal motion-cluster 95\% interval of $[4.37,14.09]$ pp and a Holm-adjusted $p=0.0102$ within the exploratory family of nine comparisons (Table~\ref{tab:paired-all}). BABEL-QA contributed seven additional correct answers (18 to 25 of 60) and HuMMan-QA contributed fourteen (134 to 148 of 170). Sixteen of these 21 net gains came from questions asking which body part was used before or after a reference event.

Joint Phases corrected 25 action answers and lost 27, and it corrected six direction answers and lost eight (Figure~\ref{fig:query}). The body-part gains brought the overall test difference to 17 additional correct answers, or $+1.84$~pp (95\% interval $[-0.46,4.10]$). On validation, Joint Phases also gained body-part answers ($+10/233$), while losses on action ($-14/607$) and direction ($-4/66$) reversed the overall difference. BABEL-QA accounts for 72 of the 76 test direction questions.

Coordination gained 11 test answers overall, Chain Relations gained three, and All Extensions gained eight (Table~\ref{tab:test-main}). The combined gain was less than half that of Joint Phases alone. All Extensions gained 14 answers on HuMMan-QA and lost six on BABEL-QA. All four configurations with extensions scored below Compact SMD on validation, where it answered 749/906 questions correctly (Table~\ref{tab:validation}).

\subsection{Budget and matched prompts}
\input{tables/controls}
Expanded-budget SMD yielded nine additional correct test answers overall, eight of them on body-part questions. The differences on validation were $-14$ and $-1$ (Table~\ref{tab:controls}). On 666 test questions with identical token sequences, the expanded-budget adapter corrected 30 answers and lost 20. On the 260 questions with different prompts, it corrected 16 and lost 17. The overall gain was concentrated on the questions where the adapters received the same test input.

\subsection{Additional individual angles recover part of the body-part gain}
Additional Angles and Joint Phases produced similar mean test prompt lengths (2,897 and 2,912 tokens). Additional Angles answered 159 body-part questions correctly, between Compact SMD (152) and Joint Phases (173). Compared with Joint Phases, Additional Angles gained eight body-part answers and lost 22, a difference of $-6.09$~pp (nominal 95\% interval $[-10.97,-1.33]$). The motion-level test gave $p=0.019$ before correction and $p=0.155$ after Holm adjustment.

\subsection{Reordering phase records shifts the balance among queries}
Part-ordered Joint Phases retained the same facts and token counts as Joint Phases for all 2,033 motions. The order of phase-level records differed on 297 of the 321 test motions. Relative to Joint Phases, Part-ordered Joint Phases gained three action answers and four direction answers and lost four body-part answers. On validation it tied on action, gained six on direction, and lost five on body parts. In one clip, reordering coincided with an action gain and a body-part loss (Appendix~\ref{app:ordering-case}). The three control contrasts for test body-part questions had Holm-adjusted $p$-values above 0.05 (Table~\ref{tab:controls}).

\subsection{Input length and training cost}
Compact SMD averaged 1,407 input tokens per test question, compared with 3,390 for Coordination, 3,377 for Chain Relations, and 6,865 for All Extensions. Five training epochs required 13.87 GPU-hours for Compact SMD, 30.57 for Joint Phases, and 78.55 for All Extensions (Table~\ref{tab:cost}). All Extensions used the most training time and produced a smaller overall test gain than Joint Phases.

%% file: tables/controls.tex
\begin{table*}[tbp]
\centering
\small
\caption{Paired representation controls. Gains and losses count answers correct only under the first and second conditions, respectively. Differences and unadjusted motion-cluster bootstrap intervals are in percentage points. Body-part $p$-values use Holm correction over nine contrasts per split.}\label{tab:controls}
\setlength{\tabcolsep}{3.5pt}
\begin{tabular}{@{}llrrrrrrr@{}}
\toprule
 & & \multicolumn{3}{c}{All queries} & \multicolumn{4}{c}{Body part} \\
\cmidrule(lr){3-5}\cmidrule(l){6-9}
Contrast & Split & $+/-$ & $\Delta$ & 95\% CI & $+/-$ & $\Delta$ & 95\% CI & $p_{\rm Holm}$ \\
\midrule
\shortstack[l]{Expanded-budget SMD\\vs.\ Compact SMD} & Val & 41/55 & $-1.55$ & $[-4.22, 0.97]$ & 16/17 & $-0.43$ & $[-5.38, 4.86]$ & 1.000 \\
 & Test & 46/37 & $+0.97$ & $[-1.36, 3.15]$ & 14/6 & $+3.48$ & $[0.43, 6.72]$ & 0.384 \\
\shortstack[l]{SMD + Additional Angles\\vs.\ SMD + Joint Phases} & Val & 38/46 & $-0.88$ & $[-2.99, 1.11]$ & 10/13 & $-1.29$ & $[-5.36, 2.90]$ & 1.000 \\
 & Test & 42/59 & $-1.84$ & $[-4.09, 0.52]$ & 8/22 & $-6.09$ & $[-10.97, -1.33]$ & 0.155 \\
\shortstack[l]{Part-ordered Joint Phases\\vs.\ SMD + Joint Phases} & Val & 45/44 & $+0.11$ & $[-1.93, 2.17]$ & 14/19 & $-2.15$ & $[-6.61, 2.60]$ & 1.000 \\
 & Test & 42/39 & $+0.32$ & $[-1.72, 2.40]$ & 8/12 & $-1.74$ & $[-5.93, 2.31]$ & 0.607 \\
\bottomrule
\end{tabular}
\end{table*}

%% file: sections/discussion.tex
\section{Discussion and Limitations}
Shared phases describe regional activity on one timeline. That information is directly relevant to questions about which regions moved before or after an event, the two relations that accounted for most of the body-part gain. Action labels can distinguish movements that involve similar sets of regions. Joint Phases confused \emph{Cross Arm Kick} with \emph{Cross Step} in one example and corrected a cartwheel error in another (Appendix~\ref{app:examples}). These examples highlight the importance of testing whether a summary preserves the temporal or geometric pattern that distinguishes the offered actions.

The controls compare budget, information type, and ordering. The smaller body-part gain from Additional Angles at similar mean length shows that adding records of individual joints gives a different result from summarizing regional activity on a shared timeline. Reordering the same facts shifted the balance of answers across query types. Studies that vary evidence position within a test prompt offer a related perspective on order sensitivity~\cite{lostmiddle}. Here, the comparison changes order during both training and evaluation. Adaptation also matters for the budget comparison, which gained correct answers on questions that supplied identical test inputs to the separately fitted models.

Body-part questions also require interpreting the action and the reference event. The compact rule decoder answered only four of 230 body-part test questions and got one correct. A question-only frequency prior got 101 correct (Appendix~\ref{app:ordering-case}), which indicates how much the answer labels themselves can reveal. In visual QA, pairing the same question with similar images that require different answers is one way to reduce reliance on language priors~\cite{vqapriors}.

The comparisons cover candidate-answer motion QA on two public datasets with one base model and one training seed. The motion-cluster intervals describe variation across motions for the fitted adapters. The budget comparison is restricted to compact descriptions because the longest unabridged SMD input exceeded the available training memory. The Joint Phases condition bundles adaptive boundaries with regional summaries, so their individual contributions remain unresolved.

%% file: sections/conclusion.tex
\section{Conclusion}
Shared phases and regional activity gave the largest body-part gain on BABEL-QA and HuMMan-QA. The gains were concentrated in questions about which body part was used before or after an event. Action and direction accuracy showed no consistent gains across representations. These findings make query type a useful organizing principle for designing and evaluating structured motion descriptions.

%% file: appendix/implementation.tex
\section{Kinematic and training implementation}
\label{app:implementation}

\paragraph{Skeleton and angles.}
The 22 joints, in release order starting at zero, are pelvis, left/right hips, spine 1, left/right knees, spine 2, left/right ankles, spine 3, left/right feet, neck, left/right collars, head, left/right shoulders, left/right elbows and left/right wrists. For local pelvis coordinates, the unit right axis follows the vector from left to right hip. The up-axis candidate points from the hip midpoint to the pelvis. We remove its projection on the right axis, normalize, and take up crossed with right as forward. Local coordinates subtract pelvis position before projection. The trunk reference uses the shoulder line and pelvis-to-neck vector. The SMD geometry implementation uses the corresponding forward/up/right axis permutation internally.

The 26 channels comprise three pelvis Euler angles (tilt, lateral tilt and rotation, intrinsic ZXY), bilateral hip flexion, adduction and rotation (six), bilateral knee flexion and ankle angle (four), trunk extension, lateral bending and rotation (three), bilateral shoulder flexion, adduction and rotation (six), bilateral elbow flexion (two), and neck flexion and lateral tilt (two). Knee and elbow use the angle between consecutive directed segments. The ankle subtracts $90^\circ$ from the shank--foot angle. The hip and shoulder proxies for axial rotation use the orientation of the downstream segment after adjustment for the two proximal angles.

\paragraph{Validity and activity.}
We compute derived geometry in double precision. A required segment shorter than 1\,mm or a plane projection below 0.10 of the vector length makes its angle unavailable. The orthogonalized up axis must also exceed the length and relative-projection thresholds. Pelvis Euler components require $|\cos\beta|\geq0.10$ for the middle angle, and the hip and shoulder axial proxies require a downstream bend with sine at least 0.12. For periodic tilt, rotation or flexion channels, a jump above $180^\circ$ is repaired if its wrapped step implies at most $720^\circ/\mathrm{s}$. Faster wrapped steps mask the arrival sample. This rule applies to pelvis tilt and rotation, bilateral hip and shoulder flexion, trunk extension and neck flexion. Gaussian smoothing uses standard deviations of 0.05\,s for positions and 0.06\,s for angles, with nearest-value padding at the edges of each valid run. Central differences estimate interior velocities, with one-sided differences at the ends. Angular hysteresis uses $20/10^\circ/\mathrm{s}$ for entry/retention. Linear hysteresis uses $0.075/0.035$\,m/s. Same-sign active runs shorter than 0.15\,s become stable.

\paragraph{The 16 ordered coordination pairs.}
On each side we pair trunk extension with shoulder flexion, shoulder flexion with elbow flexion, pelvis tilt with hip flexion, hip flexion with knee flexion, and knee flexion with ankle angle. Four right--left homologous pairs use shoulder flexion, elbow flexion, hip flexion or knee flexion. The final two pair shoulder flexion with contralateral hip flexion, once per side. Direction sectors are centered on multiples of $45^\circ$. An active pair with resultant speed below $5^\circ/\mathrm{s}$ carries an unresolved direction. Active sectors shorter than 0.10\,s are merged only between matching active neighbors. Onset and offset lags are the time of the second channel's event minus that of the first, with unknown lags assigned to censored boundaries.

\paragraph{Phase and chain records.}
An event considered for a phase boundary requires an angular excursion of at least $2^\circ$ or pelvis translation of at least 0.01\,m. The corresponding thresholds for a strong event are $7.5^\circ$ and 0.035\,m. Each cluster is placed at the lower median time of its strong events, or of all its events if none is strong. Prevailing channel states are compared over 0.20\,s on each side. Phases normally last at least 0.25\,s, with support from strong same-channel transitions allowing intervals as short as two frames. Boundary and state records retain the same phase numbering across text blocks.

Chain Relations uses pelvis--shoulder--elbow--wrist and pelvis--hip--knee--ankle--foot chains on each side. Endpoint records include world and pelvis-relative coordinates, path lengths over valid adjacent samples, net displacements and distance extrema. Local intervals use chain speed (entry/retention $0.10/0.06$\,m/s) and distance-change speed ($0.06/0.03$\,m/s) with 0.20\,s persistence. Segment displacement changes are resolved along world axes and along the net endpoint displacement, with the latter projection defined for displacements of at least 0.03\,m. Opposing segment projections within a step and reversals across time are distinct descriptors.

\paragraph{Numerical consistency and boundary detection.}
Across 48,527 valid frame--angle comparisons in 12 training clips, median and maximum absolute differences from the SMD implementation were $1.07\times10^{-14}$ and $1.67\times10^{-10}$ degrees. The maximum chain closure residual on development clips was $3.55\times10^{-15}$\,m. These values quantify floating-point consistency. In 32 synthetic translation sequences, Joint Phases recovered both boundaries in 18 sequences with a median absolute timing error of one frame. The remaining 14 were below the activity or strong-displacement thresholds. Measurement accuracy on real motion would require independent kinematic references.

\paragraph{Text selection and ordering.}
SMD lines retain the released channel names and descriptions. The phase-boundary template selects one representative event. For phase-state lines, the representative active angle and pelvis axis are selected separately by active frame count, then by observed range and channel name. The template retains integer activity counts and reports net changes to $0.1^\circ$ or 0.001\,m, with bounds for nonzero values below reporting precision.

Selection ranks rendered lines in up to 16 relative-time bins (about eight seconds per bin). Within each extension slot it cycles through record types and entities, retaining whole lines that fit the token budget. The rule was chosen on 24 BABEL training clips of at least 60\,s. Selected lines are sorted chronologically. Part-ordered Joint Phases groups phase-state lines by body region and sorts by phase within each group. It preserves the phase-boundary block and keeps multi-region lines intact.

\paragraph{Adaptation and evaluation.}
We use SMD code revision \texttt{cfa11df91778}, QA release revision \texttt{b401ce818907}, and Qwen2.5-7B-Instruct weights revision \texttt{a09a35458c70}. Training uses PyTorch 2.7.1 with CUDA 12.6, Transformers 4.57.1, PEFT 0.18.1 and bitsandbytes 0.48.2. The implementation uses memory-efficient attention, non-reentrant activation checkpointing, and CPU offloading of checkpoint inputs from 4,096 tokens.

\begin{center}
\small
\begin{tabularx}{\linewidth}{@{}lX@{}}
\toprule
Setting & Value \\
\midrule
Hardware and batch & Four NVIDIA GeForce RTX 2080 Ti GPUs (11\,GiB each). One example per GPU and two accumulation steps yield eight examples per full update, with a five-example final update each epoch. \\
Precision & Double-quantized 4-bit NF4 base weights, FP16 mixed-precision computation, FP32 adapter parameters and optimizer states. \\
LoRA & Rank 16, $\alpha=32$, dropout 0.05. Adapters are applied to the query, key, value, attention-output, gate, up and down projections (40,370,176 trainable parameters). \\
Optimization & AdamW, peak learning rate $10^{-4}$, weight decay 0.01, gradient norm clipping at 1, and 241 warmup updates followed by cosine decay. Five epochs give 2,410 updates. \\
Sequence lengths & The 8,192-token budget applies to motion text. Complete training sequences use ceilings of 8,296 tokens for Compact SMD and the four module conditions and 8,347 tokens for the budget, angle and order controls. Inference reserves 32 new tokens within a 32,768-token context. \\
\bottomrule
\end{tabularx}
\end{center}

Seed 42 fixes sample order and choice lists across conditions. Each epoch, questions with more than ten choices use nine randomly drawn distractors shuffled with the answer. Other training questions keep the released order. The loss averages supervised token cross-entropy within each question, then weights questions equally within the update. Validation and test choice counts for Action, Body Part and Direction are, respectively, ten, eight and four in BABEL-QA and ten, ten and six in HuMMan-QA.

%% file: appendix/details.tex
\section{Experimental conditions and score breakdowns}
\label{app:breakdowns}
For context, the released Top-3 SMD adapter with unquantized FP16 inference answered 289/393 BABEL-QA and 486/533 HuMMan-QA test questions correctly. The conditions in Table~\ref{tab:design-key} use adapters fitted on the motion-disjoint split described in Section~\ref{sec:setup}. In the ordering contrast, SMD + Joint Phases supplies the phase-ordered reference.

\begin{table}[h!]
\centering\small
\caption{Experimental conditions and the motion descriptions used to fit their adapters.}
\label{tab:design-key}
\begin{tabularx}{\linewidth}{@{}lX@{}}
\toprule
Condition & Motion text supplied to the adapter\\
\midrule
Compact SMD & Released Top-3 events selected within a fixed compact base slot.\\
SMD + Coordination & Compact SMD plus angle-pair directions and activity timing.\\
SMD + Joint Phases & Compact SMD plus shared phase boundaries and phase-level states.\\
SMD + Chain Relations & Compact SMD plus chain trajectories and segment-vector changes.\\
SMD + All Extensions & Compact SMD plus all six independently selected extension blocks.\\
Expanded-budget SMD & Top-3 SMD events selected under the full motion-token budget.\\
SMD + Additional Angles & Compact SMD plus budget-limited All-26 SMD angle records outside the Top-3 channels.\\
Part-ordered Joint Phases & SMD + Joint Phases with phase-state records ordered by body region and then time.\\
\bottomrule
\end{tabularx}
\end{table}

Tables~\ref{tab:validation} and~\ref{tab:dataset-detail} report validation scores and the dataset breakdown. Table~\ref{tab:cost} summarizes training cost and prompt length. Table~\ref{tab:paired-all} reports the paired body-part comparisons.
\input{tables/validation}
\input{tables/dataset_detail}
\input{tables/cost}
\clearpage
\input{tables/paired_all}

\section{Rule-based decoding and a record-ordering example}
\label{app:ordering-case}
\paragraph{Rule coverage and reasons for abstention.}
The decoder parses the question and choices, locates the event named in the question, then scores candidate body regions over the requested time window. The compact input contains the SMD and phase records supplied to SMD + Joint Phases. The full input contains all released Top-3 SMD and adaptive phase records before budget selection.

\input{tables/rule_outcomes}

The compact and full inputs yielded the same four correct validation answers and the same correct test answer. All five questions asked about body parts before or after leg activity in HuMMan-QA, and SMD + Joint Phases answered all five correctly. On test, the full input reduced the number of supported anchors with no matching event from 58 to 24, while increasing cases with multiple matching events from 38 to 51 and anatomical ties from 9 to 24. For example, a pelvis measurement can support both \emph{Hips} and \emph{Waist}. A prior using training-label frequencies and the offered options answered 101/230 test questions correctly.

\paragraph{A trade-off under record ordering.}
For a HuMMan-QA motion (\texttt{p100062\_a000208}), Part-ordered Joint Phases changed the action prediction from \emph{Reverse Lunge} to the correct \emph{Knee Lift}. For the body-part question on the same motion, it changed the correct \emph{Waist} to \emph{Lower Back}. The two inputs contain the same phase-state lines and the same number of tokens.

\paragraph{Data and reference implementation.}
The QA data come from the \href{https://huggingface.co/datasets/zyyy12138/motion-smd-data}{SMD dataset release}. The Top-3 baseline descriptions and answer extraction use the \href{https://github.com/yaozhang182/motion-smd}{SMD reference implementation}.

%% file: tables/validation.tex
\begin{table*}[tbp]
\centering
\small
\caption{Validation results, shown as correct answers (accuracy in \%). Dataset columns pool all query types. Query columns pool both datasets. The last three rows report the representation controls.}\label{tab:validation}
\setlength{\tabcolsep}{3.4pt}
\begin{tabular}{@{}lrrrrrr@{}}
\toprule
Representation & BABEL & HuMMan & Action & Body part & Direction & Overall \\
Questions & 384 & 522 & 607 & 233 & 66 & 906 \\
\midrule
Compact SMD & 270 (70.31) & 479 (91.76) & 522 (86.00) & 180 (77.25) & 47 (71.21) & 749 (82.67) \\
SMD + Coordination & 257 (66.93) & 475 (91.00) & 504 (83.03) & 183 (78.54) & 45 (68.18) & 732 (80.79) \\
SMD + Joint Phases & 257 (66.93) & 484 (92.72) & 508 (83.69) & 190 (81.55) & 43 (65.15) & 741 (81.79) \\
SMD + Chain Relations & 248 (64.58) & 471 (90.23) & 498 (82.04) & 179 (76.82) & 42 (63.64) & 719 (79.36) \\
SMD + All Extensions & 255 (66.41) & 481 (92.15) & 509 (83.86) & 184 (78.97) & 43 (65.15) & 736 (81.24) \\
\midrule
Expanded-budget SMD & 262 (68.23) & 473 (90.61) & 513 (84.51) & 179 (76.82) & 43 (65.15) & 735 (81.13) \\
SMD + Additional Angles & 255 (66.41) & 478 (91.57) & 503 (82.87) & 187 (80.26) & 43 (65.15) & 733 (80.91) \\
Part-ordered Joint Phases & 263 (68.49) & 479 (91.76) & 508 (83.69) & 185 (79.40) & 49 (74.24) & 742 (81.90) \\
\bottomrule
\end{tabular}
\end{table*}

%% file: tables/dataset_detail.tex
\begin{table*}[tbp]
\centering
\small
\caption{Correct answers by dataset and query type. HuMMan-QA direction questions represent one validation motion and two test motions.}\label{tab:dataset-detail}
\setlength{\tabcolsep}{4pt}
\begin{tabular}{@{}llrrrrrr@{}}
\toprule
& & \multicolumn{3}{c}{BABEL-QA} & \multicolumn{3}{c}{HuMMan-QA} \\
\cmidrule(lr){3-5}\cmidrule(l){6-8}
Split & Representation & Action & Body part & Direction & Action & Body part & Direction \\
\midrule
Validation & Compact SMD & 204/271 & 20/49 & 46/64 & 318/336 & 160/184 & 1/2 \\
 & SMD + Coordination & 190/271 & 23/49 & 44/64 & 314/336 & 160/184 & 1/2 \\
 & SMD + Joint Phases & 190/271 & 25/49 & 42/64 & 318/336 & 165/184 & 1/2 \\
 & SMD + Chain Relations & 184/271 & 23/49 & 41/64 & 314/336 & 156/184 & 1/2 \\
 & SMD + All Extensions & 191/271 & 22/49 & 42/64 & 318/336 & 162/184 & 1/2 \\
 & Expanded-budget SMD & 196/271 & 23/49 & 43/64 & 317/336 & 156/184 & 0/2 \\
 & SMD + Additional Angles & 189/271 & 24/49 & 42/64 & 314/336 & 163/184 & 1/2 \\
 & Part-ordered Joint Phases & 187/271 & 27/49 & 49/64 & 321/336 & 158/184 & 0/2 \\
\midrule
Test & Compact SMD & 201/261 & 18/60 & 50/72 & 334/359 & 134/170 & 4/4 \\
 & SMD + Coordination & 202/261 & 20/60 & 46/72 & 338/359 & 142/170 & 4/4 \\
 & SMD + Joint Phases & 198/261 & 25/60 & 48/72 & 335/359 & 148/170 & 4/4 \\
 & SMD + Chain Relations & 198/261 & 20/60 & 46/72 & 332/359 & 144/170 & 4/4 \\
 & SMD + All Extensions & 197/261 & 20/60 & 46/72 & 338/359 & 144/170 & 4/4 \\
 & Expanded-budget SMD & 207/261 & 21/60 & 47/72 & 332/359 & 139/170 & 4/4 \\
 & SMD + Additional Angles & 196/261 & 21/60 & 52/72 & 330/359 & 138/170 & 4/4 \\
 & Part-ordered Joint Phases & 195/261 & 23/60 & 52/72 & 341/359 & 146/170 & 4/4 \\
\bottomrule
\end{tabular}
\end{table*}

%% file: tables/cost.tex
\begin{table*}[tbp]
\centering
\small
\caption{Selected checkpoints, training costs, and input lengths. Training GPU-hours sum training time across four GPUs over five epochs per condition. Mean input length is computed over test prompts.}\label{tab:cost}
\setlength{\tabcolsep}{4pt}
\begin{tabular}{@{}lrrr@{}}
\toprule
Representation & Selected epoch & Training GPU-hours & Mean test prompt (tokens) \\
\midrule
Compact SMD & 5 & 13.87 & 1,407 \\
SMD + Coordination & 5 & 32.94 & 3,390 \\
SMD + Joint Phases & 4 & 30.57 & 2,912 \\
SMD + Chain Relations & 4 & 32.73 & 3,377 \\
SMD + All Extensions & 5 & 78.55 & 6,865 \\
Expanded-budget SMD & 4 & 26.42 & 1,814 \\
SMD + Additional Angles & 4 & 29.91 & 2,897 \\
Part-ordered Joint Phases & 5 & 29.90 & 2,912 \\
\bottomrule
\end{tabular}
\end{table*}

%% file: tables/paired_all.tex
\begin{table*}[tbp]
\centering
\small
\caption{Nine exploratory contrasts for pooled body-part questions. Gains and losses count answers correct only under the first and second conditions, respectively. Differences and unadjusted 95\% motion-cluster bootstrap intervals are in percentage points. The table reports two-sided motion-level sign-permutation $p$-values and their within-split Holm adjustments.}\label{tab:paired-all}
\setlength{\tabcolsep}{3.0pt}
\begin{tabular}{@{}lrrrrrrrr@{}}
\toprule
 & \multicolumn{4}{c}{Validation (233 questions)} & \multicolumn{4}{c}{Test (230 questions)} \\
\cmidrule(lr){2-5}\cmidrule(l){6-9}
Contrast & $+/-$ & $\Delta$ [95\% CI] & $p$ & $p_{\rm Holm}$ & $+/-$ & $\Delta$ [95\% CI] & $p$ & $p_{\rm Holm}$ \\
\midrule
\shortstack[l]{SMD + Coordination\\vs.\ Compact SMD} & 15/12 & $+1.29$ $[-3.00, 5.91]$ & 0.7048 & 1.0000 & 23/13 & $+4.35$ $[-0.88, 9.73]$ & 0.1655 & 0.4966 \\
\shortstack[l]{SMD + Joint Phases\\vs.\ Compact SMD} & 24/14 & $+4.29$ $[-1.23, 9.69]$ & 0.1764 & 1.0000 & 27/6 & $+9.13$ $[4.37, 14.09]$ & 0.0011 & 0.0102 \\
\shortstack[l]{SMD + Chain Relations\\vs.\ Compact SMD} & 20/21 & $-0.43$ $[-6.90, 6.12]$ & 1.0000 & 1.0000 & 21/9 & $+5.22$ $[0.49, 9.92]$ & 0.0639 & 0.3836 \\
\shortstack[l]{SMD + All Extensions\\vs.\ Compact SMD} & 26/22 & $+1.72$ $[-6.19, 9.91]$ & 0.7604 & 1.0000 & 21/9 & $+5.22$ $[0.44, 10.00]$ & 0.0722 & 0.3836 \\
\shortstack[l]{Expanded-budget SMD\\vs.\ SMD + Joint Phases} & 16/27 & $-4.72$ $[-10.57, 1.42]$ & 0.1704 & 1.0000 & 8/21 & $-5.65$ $[-10.48, -1.27]$ & 0.0322 & 0.2252 \\
\shortstack[l]{SMD + Additional Angles\\vs.\ Compact SMD} & 20/13 & $+3.00$ $[-2.28, 8.84]$ & 0.3767 & 1.0000 & 20/13 & $+3.04$ $[-1.51, 7.50]$ & 0.3035 & 0.6071 \\
\shortstack[l]{Expanded-budget SMD\\vs.\ Compact SMD} & 16/17 & $-0.43$ $[-5.38, 4.86]$ & 1.0000 & 1.0000 & 14/6 & $+3.48$ $[0.43, 6.72]$ & 0.0762 & 0.3836 \\
\shortstack[l]{SMD + Additional Angles\\vs.\ SMD + Joint Phases} & 10/13 & $-1.29$ $[-5.36, 2.90]$ & 0.6945 & 1.0000 & 8/22 & $-6.09$ $[-10.97, -1.33]$ & 0.0194 & 0.1548 \\
\shortstack[l]{Part-ordered Joint Phases\\vs.\ SMD + Joint Phases} & 14/19 & $-2.15$ $[-6.61, 2.60]$ & 0.4757 & 1.0000 & 8/12 & $-1.74$ $[-5.93, 2.31]$ & 0.5455 & 0.6071 \\
\bottomrule
\end{tabular}
\end{table*}

%% file: tables/rule_outcomes.tex
\begin{center}\small
\begin{tabular}{@{}lrrrr@{}}
\toprule
 & \multicolumn{2}{c}{Validation} & \multicolumn{2}{c}{Test} \\
\cmidrule(lr){2-3}\cmidrule(l){4-5}
Outcome & Compact & Full & Compact & Full \\
\midrule
No rule for the named anchor & 92 & 92 & 100 & 100 \\
Supported anchor, no matching event & 62 & 17 & 58 & 24 \\
Multiple admissible anchor events & 37 & 53 & 38 & 51 \\
Resulting time window too short & 18 & 24 & 14 & 18 \\
Competing labels share an anatomical proxy & 12 & 33 & 9 & 24 \\
Activity evidence below threshold & 6 & 5 & 7 & 6 \\
Candidate scores too close & 1 & 0 & 0 & 0 \\
Answer returned & 5 & 9 & 4 & 7 \\
\midrule
All questions & 233 & 233 & 230 & 230 \\
\bottomrule
\end{tabular}
\end{center}

%% file: appendix/cases.tex
\clearpage
\section{Action predictions and kinematic evidence}
\label{app:examples}
We selected examples of an improvement and an error after scoring. Each strip shows right--up and forward--up projections of the released skeleton at the same sampling times. Frames were sampled across the whole clip independently of event labels and reference boundaries. Input intervals are given in frames at 20\,Hz.

\begin{figure}[h!]
\centering
\includegraphics[width=.72\linewidth]{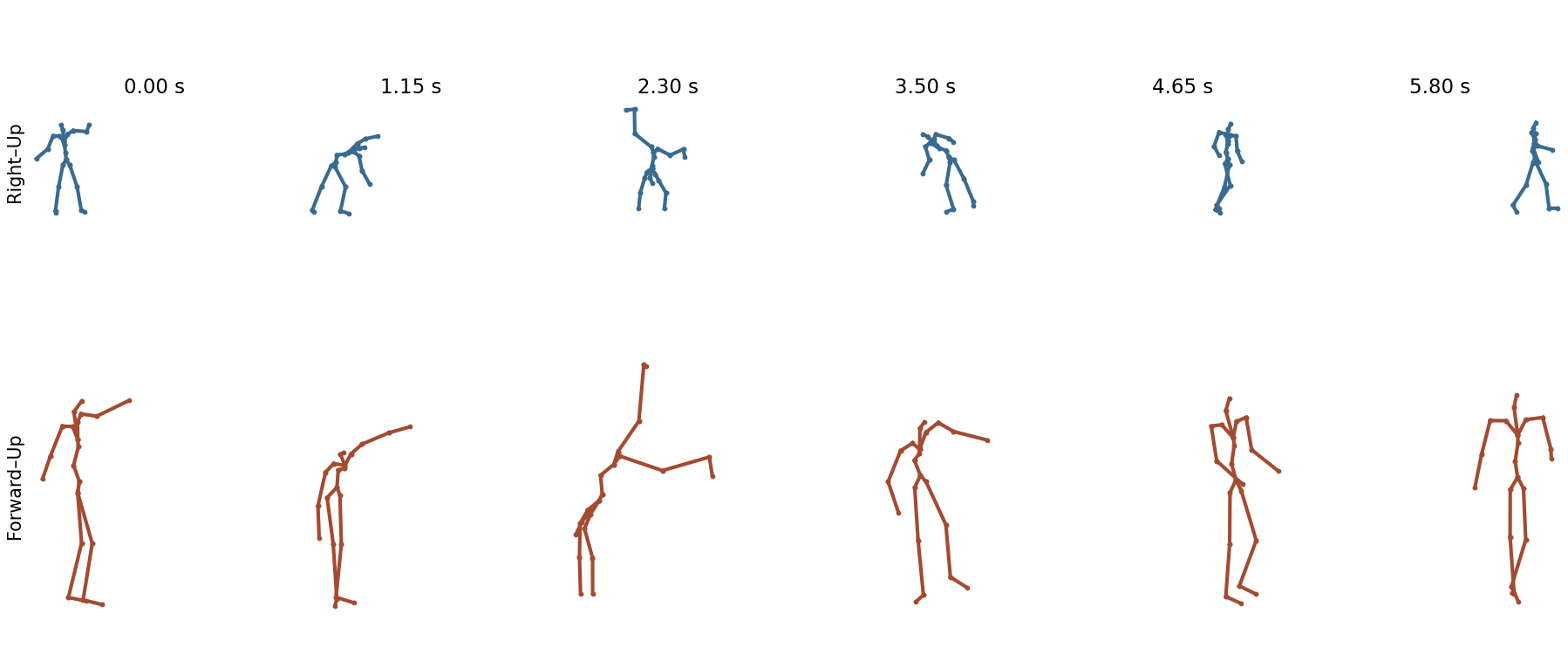}
\caption{Six frames from BABEL-QA motion 3710, which includes a cartwheel.}
\label{fig:cartwheel}
\end{figure}
\noindent\textbf{Cartwheel.}
\emph{What action does the person do while they move right?} The offered answers were jog, place something, run, flip, knock, cartwheel, stand up, kneel, squat, and walk.
Compact SMD answered \emph{run}, and SMD + Joint Phases gave the reference answer \emph{cartwheel}. Compact SMD describes a 3.24\,m displacement and a $+0.03$\,m height change across the clip. The phase-state excerpt “pelvis rotation 7 increasing frames, net $+94.5^\circ$” covers frames $[28,35)$. The same record gives a 0.246\,m rightward pelvis displacement. The rotation and the inversion in Figure~\ref{fig:cartwheel} are consistent with a cartwheel. For a question about the action before forward motion in the same clip, Compact SMD answered \emph{cartwheel} correctly and SMD + Joint Phases answered \emph{jump}.

\begin{figure}[h!]
\centering
\includegraphics[width=.72\linewidth]{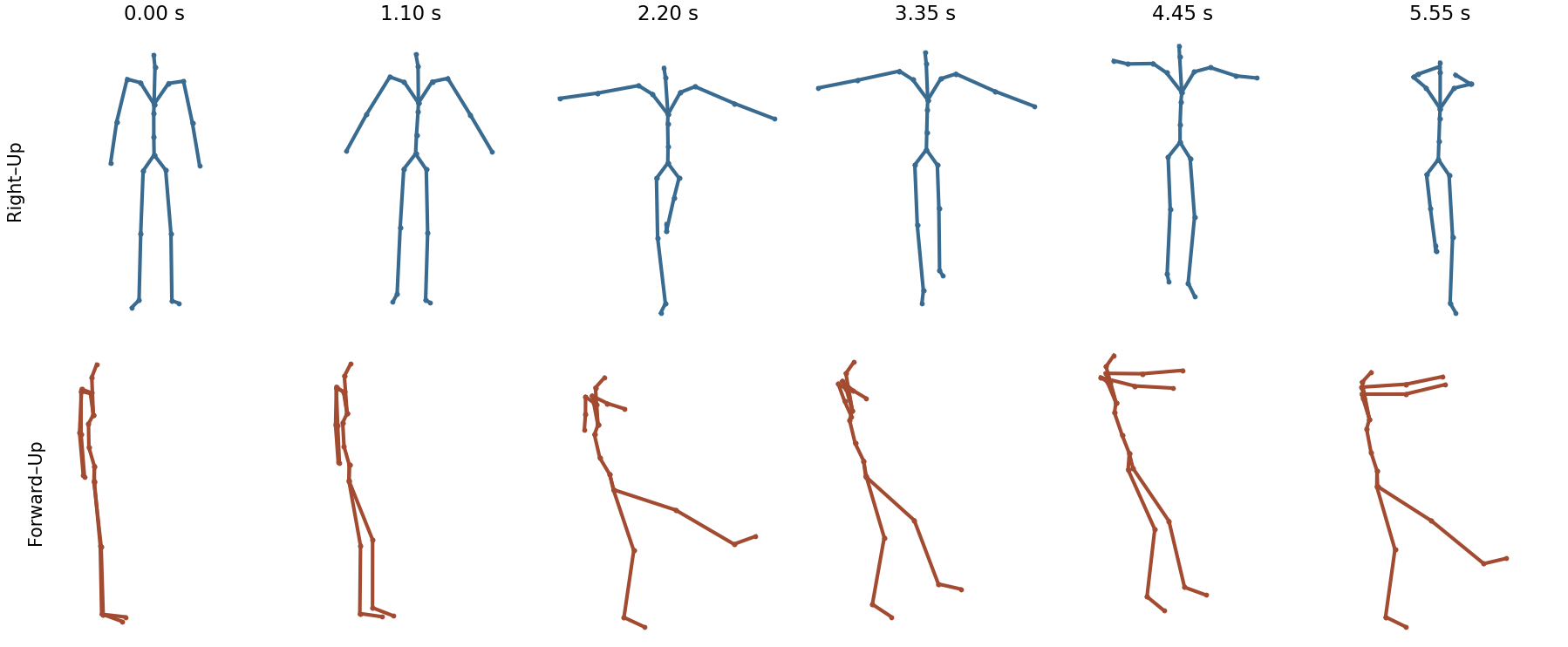}
\caption{HuMMan-QA motion \texttt{p000558\_a000150}. The forward--up projection shows leg extension during concurrent arm movement.}
\label{fig:kick}
\end{figure}
\noindent\textbf{Cross-arm kick.}
\emph{What action does the person do while they use their Legs?} Candidates were Cross Step, Elbow Curl, Cross Arm Kick, Front Leg Stretch, Back Squeeze, Forward Arm Stretch, Head Turn Front, Lateral Step, Knee to Elbow, and Hamstring Curl.
Compact SMD answered \emph{Cross Arm Kick} correctly, and SMD + Joint Phases answered \emph{Cross Step}. The SMD input describes 0.02\,m of clip displacement. In frames $[45,52)$, the phase-state excerpt reads “left shoulder flexion 6 increasing/1 decreasing frames, net $+84.1^\circ$” and reports coverage gaps in both arms. The next interval reports increasing left hip flexion. Figure~\ref{fig:kick} shows concurrent arm and leg movement. The two actions differ in how those movements are executed, illustrating why regional activity alone offers limited evidence for this distinction.

%% file: appendix/chat_example.tex
\section{Training and inference prompts}
\label{app:chat-example}
The Qwen2.5-7B-Instruct chat template supplies the system message and role
delimiters. The training example below shows the prompt and reference
response for SMD + All Extensions on a BABEL-QA question. The bracketed
omission marks the remaining motion records.

\begingroup\small
\begin{verbatim}
<|im_start|>system
You are Qwen, created by Alibaba Cloud. You are a helpful assistant.<|im_end|>
<|im_start|>user
You are an expert in biomechanics and human motion analysis.
You are given a structured motion analysis describing a person's movements.

[Motion Analysis]
Motion | 273 frames at 20 Hz | [start,end) denotes frames
[... remaining motion text omitted ...]
[End Motion Analysis]

Question: What action does the person do while they move forward?
Options:
  A. take/pick something up
  B. walk
  C. catch
  D. squat
  E. jog
  F. place something
  G. jumping jacks
  H. crawl
  I. kneel
  J. stand up

Answer with the correct option text only.<|im_end|>
<|im_start|>assistant
walk<|im_end|>
\end{verbatim}
\endgroup

The training sequence contains 8,296 tokens. The loss covers the assistant
answer and its end-of-message token.

\paragraph{Inference on the body-part example.}
For the HuMMan-QA example in Section~\ref{sec:methods}, both conditions
receive the question, options, and task instruction shown below. The
preceding system message, user instructions, and motion records are omitted.
\begingroup\small
\begin{verbatim}
Question: What body part does the person use before they use their Legs?
Options:
  A. Waist
  B. Full Body
  C. Arms
  D. Lower Back
  E. Calves
  F. Hands
  G. Chest
  H. Torso
  I. Legs
  J. Hips

Answer with the correct option text only.<|im_end|>
<|im_start|>assistant
\end{verbatim}
\endgroup
Generation begins at the assistant turn. Compact SMD received 1,078 prompt
tokens and answered \emph{Hips}. SMD + Joint Phases received 2,159 prompt
tokens and answered \emph{Full Body}, the reference answer.

%% file: references.bib
@article{smd,
  author  = {Zhang, Yao and Liu, Zhuchenyang and Ploetz, Thomas and Xiao, Yu},
  title   = {Encoder-Free Human Motion Understanding via Structured Motion Descriptions},
  journal = {arXiv preprint arXiv:2604.21668v1},
  year    = {2026},
  doi     = {10.48550/arXiv.2604.21668},
  url     = {https://arxiv.org/abs/2604.21668v1}
}

@inproceedings{babel,
  author    = {Punnakkal, Abhinanda R. and Chandrasekaran, Arjun and Athanasiou, Nikos and Quiros-Ramirez, Alejandra and Black, Michael J.},
  title     = {{BABEL}: Bodies, Action and Behavior with English Labels},
  booktitle = {IEEE/CVF Conference on Computer Vision and Pattern Recognition},
  pages     = {722--731},
  year      = {2021},
  url       = {https://babel.is.tue.mpg.de/index.html},
  eprint    = {2106.09696},
  archivePrefix = {arXiv}
}

@inproceedings{babelqa,
  author    = {Endo, Mark and Hsu, Joy and Li, Jiaman and Wu, Jiajun},
  title     = {Motion Question Answering via Modular Motion Programs},
  booktitle = {Proceedings of the 40th International Conference on Machine Learning},
  series    = {Proceedings of Machine Learning Research},
  volume    = {202},
  pages     = {9312--9328},
  year      = {2023},
  eprint    = {2305.08953},
  archivePrefix = {arXiv},
  url       = {https://proceedings.mlr.press/v202/endo23a.html}
}

@inproceedings{humman,
  author    = {Cai, Zhongang and Ren, Daxuan and Zeng, Ailing and Lin, Zhengyu and Yu, Tao and Wang, Wenjia and Fan, Xiangyu and Gao, Yang and Yu, Yifan and Pan, Liang and Hong, Fangzhou and Zhang, Mingyuan and Loy, Chen Change and Yang, Lei and Liu, Ziwei},
  title     = {{HuMMan}: Multi-Modal {4D} Human Dataset for Versatile Sensing and Modeling},
  booktitle = {European Conference on Computer Vision},
  year      = {2022},
  eprint    = {2204.13686},
  archivePrefix = {arXiv},
  url       = {https://arxiv.org/abs/2204.13686}
}

@inproceedings{imore,
  author    = {Li, Chen and Sugandhika, Chinthani and Ee, Yeo Keat and Peh, Eric and Zhang, Hao and Yang, Hong and Rajan, Deepu and Fernando, Basura},
  title     = {{IMoRe}: Implicit Program-Guided Reasoning for Human Motion {Q\&A}},
  booktitle = {IEEE/CVF International Conference on Computer Vision},
  pages     = {12987--12996},
  year      = {2025},
  eprint    = {2508.01984},
  archivePrefix = {arXiv},
  url       = {https://arxiv.org/abs/2508.01984}
}

@inproceedings{motiongpt,
  author    = {Jiang, Biao and Chen, Xin and Liu, Wen and Yu, Jingyi and Yu, Gang and Chen, Tao},
  title     = {{MotionGPT}: Human Motion as a Foreign Language},
  booktitle = {Advances in Neural Information Processing Systems},
  volume    = {36},
  year      = {2023},
  doi       = {10.52202/075280-0880},
  url       = {https://proceedings.neurips.cc/paper_files/paper/2023/hash/3fbf0c1ea0716c03dea93bb6be78dd6f-Abstract-Conference.html}
}

@article{qwen,
  author  = {{Qwen Team}},
  title   = {{Qwen2.5} Technical Report},
  journal = {arXiv preprint arXiv:2412.15115},
  year    = {2024},
  doi     = {10.48550/arXiv.2412.15115},
  url     = {https://arxiv.org/abs/2412.15115}
}

@inproceedings{lora,
  author    = {Hu, Edward J. and Shen, Yelong and Wallis, Phillip and Allen-Zhu, Zeyuan and Li, Yuanzhi and Wang, Shean and Wang, Lu and Chen, Weizhu},
  title     = {{LoRA}: Low-Rank Adaptation of Large Language Models},
  booktitle = {International Conference on Learning Representations},
  year      = {2022},
  eprint    = {2106.09685},
  archivePrefix = {arXiv},
  url       = {https://openreview.net/forum?id=nZeVKeeFYf9}
}

@inproceedings{qlora,
  author    = {Dettmers, Tim and Pagnoni, Artidoro and Holtzman, Ari and Zettlemoyer, Luke},
  title     = {{QLoRA}: Efficient Finetuning of Quantized {LLMs}},
  booktitle = {Advances in Neural Information Processing Systems},
  volume    = {36},
  year      = {2023},
  doi       = {10.52202/075280-0441},
  url       = {https://proceedings.neurips.cc/paper_files/paper/2023/hash/1feb87871436031bdc0f2beaa62a049b-Abstract-Conference.html}
}

@article{vectorcoding,
  author  = {Chang, Ryan and {Van Emmerik}, Richard and Hamill, Joseph},
  title   = {Quantifying rearfoot--forefoot coordination in human walking},
  journal = {Journal of Biomechanics},
  volume  = {41},
  number  = {14},
  pages   = {3101--3105},
  year    = {2008},
  doi     = {10.1016/j.jbiomech.2008.07.024},
  url     = {https://doi.org/10.1016/j.jbiomech.2008.07.024}
}

@article{motiongpt2,
  author  = {Wang, Yuan and Huang, Di and Zhang, Yaqi and Ouyang, Wanli and Jiao, Jile and Feng, Xuetao and Xu, Dan and Tang, Shixiang},
  title   = {{MotionGPT-2}: A General-Purpose Motion-Language Model for Motion Generation and Understanding},
  journal = {IEEE Transactions on Circuits and Systems for Video Technology},
  year    = {2026},
  volume  = {36},
  number  = {8},
  pages   = {11027--11041},
  doi     = {10.1109/TCSVT.2026.3694713},
  url     = {https://ieeexplore.ieee.org/document/11527021}
}

@inproceedings{motiongpt3,
  author    = {Zhu, Bingfan and Jiang, Biao and Wang, Sunyi and Tang, Shixiang and Chen, Tao and Luo, Linjie and Zheng, Youyi and Chen, Xin},
  title     = {{MotionGPT3}: Human Motion as a Second Modality},
  booktitle = {International Conference on Learning Representations},
  year      = {2026},
  url       = {https://openreview.net/forum?id=Ha075JDMZR}
}

@article{motionllm,
  author  = {Chen, Ling-Hao and Lu, Shunlin and Zeng, Ailing and Zhang, Hao and Wang, Benyou and Zhang, Ruimao and Zhang, Lei},
  title   = {{MotionLLM}: Understanding Human Behaviors From Human Motions and Videos},
  journal = {IEEE Transactions on Pattern Analysis and Machine Intelligence},
  year    = {2026},
  volume  = {48},
  number  = {12},
  pages   = {16376--16390},
  doi     = {10.1109/TPAMI.2025.3627546},
  url     = {https://doi.org/10.1109/TPAMI.2025.3627546}
}

@article{posescript,
  author  = {Delmas, Ginger and Weinzaepfel, Philippe and Lucas, Thomas and Moreno-Noguer, Francesc and Rogez, Gr{\'e}gory},
  title   = {{PoseScript}: Linking {3D} Human Poses and Natural Language},
  journal = {IEEE Transactions on Pattern Analysis and Machine Intelligence},
  year    = {2025},
  volume  = {47},
  number  = {7},
  pages   = {5146--5159},
  doi     = {10.1109/TPAMI.2024.3407570},
  url     = {https://doi.org/10.1109/TPAMI.2024.3407570}
}

@inproceedings{posefix,
  author    = {Delmas, Ginger and Weinzaepfel, Philippe and Moreno-Noguer, Francesc and Rogez, Gr{\'e}gory},
  title     = {{PoseFix}: Correcting {3D} Human Poses with Natural Language},
  booktitle = {IEEE/CVF International Conference on Computer Vision},
  year      = {2023},
  pages     = {14972--14982},
  doi       = {10.1109/ICCV51070.2023.01379},
  url       = {https://ieeexplore.ieee.org/document/10377493}
}

@inproceedings{guo2022,
  author    = {Guo, Chuan and Zou, Shihao and Zuo, Xinxin and Wang, Sen and Ji, Wei and Li, Xingyu and Cheng, Li},
  title     = {Generating Diverse and Natural {3D} Human Motions From Text},
  booktitle = {IEEE/CVF Conference on Computer Vision and Pattern Recognition},
  year      = {2022},
  pages     = {5142--5151},
  doi       = {10.1109/CVPR52688.2022.00509},
  url       = {https://doi.org/10.1109/CVPR52688.2022.00509}
}

@article{latash2012,
  author  = {Latash, Mark L.},
  title   = {The Bliss (Not the Problem) of Motor Abundance (Not Redundancy)},
  journal = {Experimental Brain Research},
  year    = {2012},
  volume  = {217},
  number  = {1},
  pages   = {1--5},
  doi     = {10.1007/s00221-012-3000-4},
  url     = {https://link.springer.com/article/10.1007/s00221-012-3000-4}
}

@article{tomita2017,
  author  = {Tomita, Yosuke and Rodrigues, Marcos R. M. and Levin, Mindy F.},
  title   = {Upper Limb Coordination in Individuals With Stroke: Poorly Defined and Poorly Quantified},
  journal = {Neurorehabilitation and Neural Repair},
  year    = {2017},
  volume  = {31},
  number  = {10--11},
  pages   = {885--897},
  doi     = {10.1177/1545968317739998},
  url     = {https://journals.sagepub.com/doi/10.1177/1545968317739998}
}

@article{needham2015,
  author  = {Needham, Robert A. and Naemi, Roozbeh and Chockalingam, Nachiappan},
  title   = {A New Coordination Pattern Classification to Assess Gait Kinematics When Utilising a Modified Vector Coding Technique},
  journal = {Journal of Biomechanics},
  year    = {2015},
  volume  = {48},
  number  = {12},
  pages   = {3506--3511},
  doi     = {10.1016/j.jbiomech.2015.07.023},
  url     = {https://doi.org/10.1016/j.jbiomech.2015.07.023}
}

@article{fod2002,
  author  = {Fod, Ajo and Matari{\'c}, Maja J. and Jenkins, Odest Chadwicke},
  title   = {Automated Derivation of Primitives for Movement Classification},
  journal = {Autonomous Robots},
  year    = {2002},
  volume  = {12},
  number  = {1},
  pages   = {39--54},
  doi     = {10.1023/A:1013254724861},
  url     = {https://link.springer.com/article/10.1023/A%3A1013254724861}
}

@inproceedings{vemulapalli2014,
  author    = {Vemulapalli, Raviteja and Arrate, Felipe and Chellappa, Rama},
  title     = {Human Action Recognition by Representing {3D} Skeletons as Points in a {Lie} Group},
  booktitle = {IEEE Conference on Computer Vision and Pattern Recognition},
  year      = {2014},
  pages     = {588--595},
  doi       = {10.1109/CVPR.2014.82},
  url       = {https://doi.org/10.1109/CVPR.2014.82}
}

@inproceedings{amass,
  author    = {Mahmood, Naureen and Ghorbani, Nima and Troje, Nikolaus F. and Pons-Moll, Gerard and Black, Michael J.},
  title     = {{AMASS}: Archive of Motion Capture as Surface Shapes},
  booktitle = {IEEE/CVF International Conference on Computer Vision},
  year      = {2019},
  pages     = {5441--5450},
  doi       = {10.1109/ICCV.2019.00554},
  url       = {https://ieeexplore.ieee.org/document/9009460}
}

@article{lostmiddle,
  author  = {Liu, Nelson F. and Lin, Kevin and Hewitt, John and Paranjape, Ashwin and Bevilacqua, Michele and Petroni, Fabio and Liang, Percy},
  title   = {Lost in the Middle: How Language Models Use Long Contexts},
  journal = {Transactions of the Association for Computational Linguistics},
  year    = {2024},
  volume  = {12},
  pages   = {157--173},
  doi     = {10.1162/tacl_a_00638},
  url     = {https://aclanthology.org/2024.tacl-1.9/}
}

@article{vqapriors,
  author  = {Goyal, Yash and Khot, Tejas and Agrawal, Aishwarya and Summers-Stay, Douglas and Batra, Dhruv and Parikh, Devi},
  title   = {Making the {V} in {VQA} Matter: Elevating the Role of Image Understanding in Visual Question Answering},
  journal = {International Journal of Computer Vision},
  year    = {2019},
  volume  = {127},
  number  = {4},
  pages   = {398--414},
  doi     = {10.1007/s11263-018-1116-0},
  url     = {https://link.springer.com/article/10.1007/s11263-018-1116-0}
}

@article{holm,
  author  = {Holm, Sture},
  title   = {A Simple Sequentially Rejective Multiple Test Procedure},
  journal = {Scandinavian Journal of Statistics},
  year    = {1979},
  volume  = {6},
  number  = {2},
  pages   = {65--70},
  doi     = {10.2307/4615733},
  url     = {https://www.jstor.org/stable/4615733}
}
